%% file: main.tex
\documentclass[10pt,twocolumn,letterpaper]{article}
\usepackage[pagenumbers]{cvpr}

\input{preamble}
\definecolor{cvprblue}{rgb}{0.21,0.49,0.74}
\usepackage[pagebackref,breaklinks,colorlinks,allcolors=cvprblue]{hyperref}

\providecommand{\std}{}
\renewcommand{\std}[1]{{\scriptsize$\pm$#1}}
\usepackage{cuted}
\usepackage{fontawesome}

\usepackage{colortbl}
\definecolor{adaptbg}{HTML}{E9F2F9}

\def\confName{CVPR}
\def\confYear{2027}

\newcommand\nnfootnote[1]{%
  \renewcommand\thefootnote{}%
  \footnote{#1}%
  \addtocounter{footnote}{-1}%
}

\title{Knowing Where It Matters: Branching Off Demonstrations for On-Policy and Corrective Preferences in VLA Post-Training}

\author{
Sibo Tian$^{*}$ \quad
Chang Liu$^{*}$ \quad
Minghui Zheng$^{\dagger}$ \quad
Xiao Liang$^{\dagger}$ \\[0.3em]
Texas A\&M University, College Station, TX 77843\\
{\tt\small sibotian@tamu.edu, changliu.chris@tamu.edu, mhzheng@tamu.edu, xliang@tamu.edu} \\ [0.3em]
\href{https://adapreferencetree.github.io/}{\textcolor[RGB]{98,125,179}{\faGlobe~adapreferencetree.github.io}}
}

\begin{document}
\maketitle

\nnfootnote{
\hspace{-2em}
\begin{tabular}{@{}r@{\hspace{0.5em}}l@{}}
$^*$ & Equal contribution.\\
$^\dagger$ & Corresponding authors.
\end{tabular}
}

\input{sec/0_abstract}    
\input{sec/1_intro}
\input{sec/2_relatedwork}

\input{sec/3_method}
\input{sec/4_experiment}
\input{sec/5_conclusion}

\section*{LLM Usage Statement}

We used a LLM assistant to support several aspects of this work. It helped write and debug code for data collection, training, and evaluation, as well as run and monitor experiments on our compute clusters. It also assisted with editing the manuscript for grammar, clarity, and consistency. We reviewed all code and text generated or modified with LLM and take full responsibility for the content of this paper.

\section*{Acknowledgements.} This work was partially supported by the U.S. National Science Foundation under Grants 2422826 and 2527316.

{
    \small
    \bibliographystyle{ieeenat_fullname}
    \bibliography{main}
}

\input{sec/X_suppl}

\end{document}

%% file: sec/0_abstract.tex
\begin{strip}
\vspace{-0.8in}
\centering
\captionsetup{type=figure}
\includegraphics[width=\textwidth]{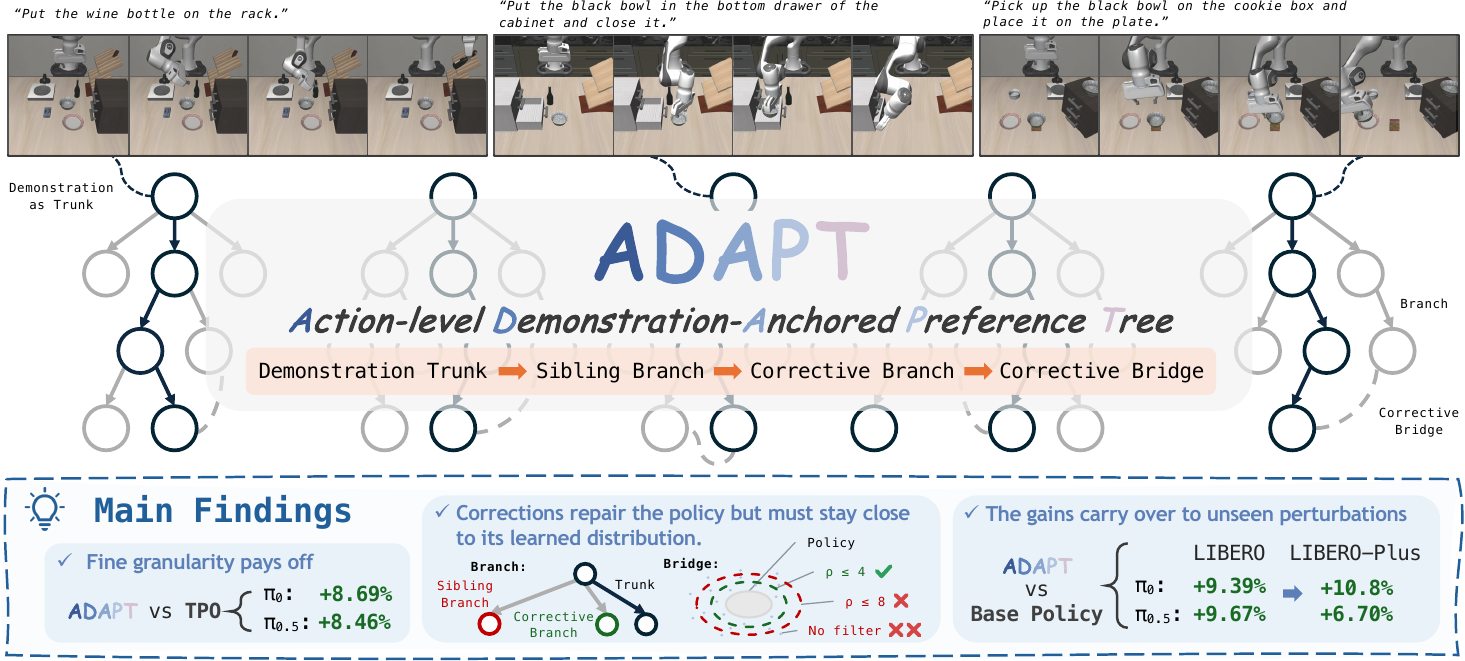}
\caption{\textbf{Overview of ADAPT.} ADAPT uses demonstration as the trunk of a tree and grows sibling branches, corrective branches, and corrective bridges from its states, so that actions are compared at the same state and labeled by reliably measured success rates.}
\label{fig:overview}
\vspace{-0.1in}
\end{strip}

\begin{abstract}
Vision-Language-Action (VLA) policies trained by imitation learning often exhibit brittle behavior at deployment. Failures during task execution can originate from subtle deviations in seemingly reasonable earlier actions, driving the policy beyond the coverage of its training demonstrations and into unfamiliar states. Existing post-training methods typically rely on trajectory-level correction, treating all actions in failed rollouts as negative and potentially penalizing valid actions without distinguishing them from the decisions responsible for failure. We introduce ADAPT (Action-level Demonstration-Anchored Preference Tree), a framework that provides fine-grained action-level preference supervision without human intervention. ADAPT uses a successful demonstration as the trunk of a tree, branching at decision points along the demonstration and at selected states reached when the policy deviates from it. At each branch state, the policy samples alternative actions to form sibling branches. For each sampled action, ADAPT also generates a corrective branch by interpolating the action toward the reference action at the corresponding trunk state, or the nearest demonstration state when the policy has deviated from the trunk. This provides a path back toward the validated demonstration. Each candidate is evaluated using policy rollouts initialized from the same state, with the observed success rate serving as a clear reward for action-level preference comparisons. When no candidate achieves sufficient success, ADAPT constructs a short bridge back to the nearest demonstration state and uses it as a correction signal only if the policy can reliably complete the remaining task from that state. Experiments on benchmarks demonstrate that ADAPT outperforms state-of-the-art post-training baselines, while real-world e-waste disassembly experiments further validate its effectiveness.
\end{abstract}

%% file: sec/1_intro.tex
\section{Introduction}

Vision-Language-Action (VLA) models have demonstrated strong capabilities in robot manipulation, enabling robots to follow natural language instructions and perform a wide range of tasks~\cite{black2025pi, intelligence2025pi, agrawal2025open}. However, reliably deploying imitation-based VLA policies in the physical world remains challenging~\cite{firoozi2025foundation}. Small deviations from the training distribution can cause the policy to produce erroneous actions, which alter subsequent observations and further compound the deviation over time. Such covariate shifts are particularly problematic for long-horizon manipulation, where a single mistake can irreversibly lead the robot away from states covered by the training data~\cite{jain2025enabling}. 

Post-training on the policy's own experience is a natural way to reduce such failures. Supervised fine-tuning (SFT)~\cite{liu2026pacer} and DAgger~\cite{ross2011reduction, kelly2019hg} collect expert actions for policy-visited states, typically through human intervention, and train the policy to imitate corrective actions and successful behaviors. However, they rely on expert-provided corrections and may underuse failed rollouts, which also contain valuable learning signals. Reward-based reinforcement learning (RL)~\cite{lu2025vla, guo2025improving, ren2025diffusion} leverages both successful and failed rollouts by optimizing sampled behaviors using reward signals, either through policy gradients or value-based advantage estimation. However, reliable rewards and value estimates can be difficult to obtain in contact-rich manipulation, where dense rewards are challenging to design~\cite{wu2021learning}. Preference-based RL~\cite{zhang2026grape, wu2026flowpro, xia2026human, tian2026neurraft} avoids explicit reward modeling and value estimation by learning from preferences between rollouts, increasing the likelihood of preferred behaviors~\cite{rafailov2023direct}. However, existing methods typically operate at the trajectory level, treating all actions in a failed rollout as negative and potentially penalizing correct actions without identifying the decisions responsible for failure.

In this work, we introduce ADAPT (Action-level Demonstration-Anchored Preference Tree), as shown in Figure~\ref{fig:overview}, which provides on-policy, corrective preference supervision without human intervention. ADAPT uses a successful demonstration as the tree trunk, with branches originating from trunk states and selected off-trunk states visited by the policy. At each branch state, multiple action chunks are sampled as sibling branches. Each branch executes its chunk from the same restored state before handing control back to the policy, enabling preference comparisons based on success rates over repeated trials. Since sibling branches cannot provide useful preferences when all sampled actions fail, ADAPT also generates corrective branches by interpolating sampled actions toward the reference action chunk at the nearest trunk state. The successful corrective branches guide the policy back toward the trunk, and their comparisons with failed policy samples yield corrective preferences for recovery.

At some off-trunk states, all branches fail, including corrective ones, leaving no preference pair and requiring a more substantial recovery strategy. ADAPT addresses these cases with a bridge that returns the robot to a nearby recoverable trunk state before handing control back to the policy. A motion planner generates the path, which ADAPT translates into policy-compatible actions by adding noise and letting the policy denoise them. Bridges are retained only if the policy reliably completes the task after takeover and the translated actions remain likely under the policy. We then optimize the policy on the preference pairs, followed by supervised fine-tuning on verified bridges. Our main contributions are summarized as follows:

\begin{itemize}
    \item We propose an action-level demonstration-anchored preference tree that provides clear training signals by comparing candidate action chunks from the same state based on subsequent policy success rates. Each preference isolates the effect of an individual action choice, preventing valid actions in failed rollouts from being penalized along with the actions actually responsible for failure.

    \item We develop two forms of automatic corrective supervision without human intervention. Corrective preferences guide policy actions toward reference actions, while verified bridges recover from states where all branches fail. Both are validated through subsequent policy rollouts.

    \item We evaluate ADAPT on LIBERO and LIBERO-Plus with two VLA policies, showing consistent gains over post-training baselines. We further validate the effectiveness of ADAPT through real-robot experiments on precision-critical e-waste disassembly.
    
\end{itemize}

%% file: sec/2_relatedwork.tex
\section{Related Work}

\subsection{Preference-Based Policy Optimization}

Preference-based reinforcement learning learns from behavioral comparisons rather than manually designed rewards~\cite{wirth2017survey}. Classical approaches use human comparisons of trajectory segments to train reward models, which then guide policy optimization~\cite{sadigh2017active,christiano2017deep,lee2021pebble}. Later work explores transformer-based preference modeling~\cite{kim2023preference}, direct policy learning from preferences without an explicit reward model~\cite{hejna2024contrastive}, and vision-language models for automated preference evaluation~\cite{wang2024rlvlmf}. Preference learning is also widely used in language model alignment through RLHF~\cite{ouyang2022training}. DPO~\cite{rafailov2023direct} further simplifies optimization by learning directly from preference pairs, without explicit reward modeling or online RL. Recent work extends preference optimization to diffusion models through objectives based on their denoising processes~\cite{wallace2024diffusion}.

Recent methods extend preference optimization to VLA models. GRAPE~\cite{zhang2026grape} evaluates entire rollouts based on task success and customized spatiotemporal constraints proposed by a vision-language model, and uses trajectory-wise preference optimization (TPO) to align the policy with different manipulation objectives. NORA-1.5~\cite{hung2025nora} uses action-conditioned world-model scores and deviations from demonstrations to construct DPO data. RedFlow~\cite{yan2026redflow} evaluates action chunks with a progress model and redirects low-scoring chunks toward better ones from similar contexts. Some other methods use human feedback. FPL~\cite{torne2026freeform} collects trajectory comparisons along language-defined preference dimensions, while APO~\cite{xia2026human} treats actions preceding human interventions as undesirable and optimizes the policy using an unpaired objective. FlowPRO~\cite{wu2026flowpro} uses teleoperated corrections after rewinding failures and prefers synthesized transitions toward human trajectories.

Existing preference-based post-training methods are limited by the granularity and reliability of their supervision. Some assign preferences at the trajectory level, potentially penalizing correct actions in failed rollouts, while others rely on proxy signals to evaluate individual actions or action chunks, which may provide less reliable assessments, especially when differences between candidate actions are subtle. Additionally, some methods compare actions from only approximately matched states, potentially introducing inconsistencies into the resulting preferences.

\subsection{Tree Structures in VLA Models}
\label{sec:related_tree}

Trees have primarily been used for test-time search in VLA models. VLAPS~\cite{neary2025improving} performs Monte Carlo tree search over an environment model using a pre-trained VLA's action distribution as the search prior, while V-VLAPS~\cite{ren2026v} adds a value predictor trained on offline rollouts. VLA-Reasoner~\cite{guo2026vla} searches over candidate action trajectories using world-model predictions. Simpler methods sample multiple actions at the current state and select among them using a learned value function~\cite{nakamoto2024vgps}, a vision-language verifier~\cite{kwok2025robomonkey}, or world-model predictions evaluated by a vision-language model~\cite{wu2025foresight}. SVA~\cite{xie2026look} bridges these approaches by distilling returns from offline tree search over a frozen VLA into a Q-value model for search-free action selection.

These methods use tree-based exploration for test-time action selection without updating the VLA, incurring additional inference costs. Their candidates mainly come from policy samples or local perturbations, limiting recovery when all samples fail. In contrast, ADAPT uses the tree during training to update the policy, eliminating deployment-time search while enabling demonstration-anchored corrective candidates beyond the policy's own samples.

%% file: sec/3_method.tex
\section{Method}
\label{sec:method}

\begin{figure*}
    \begin{center}
        \includegraphics[width=\textwidth]{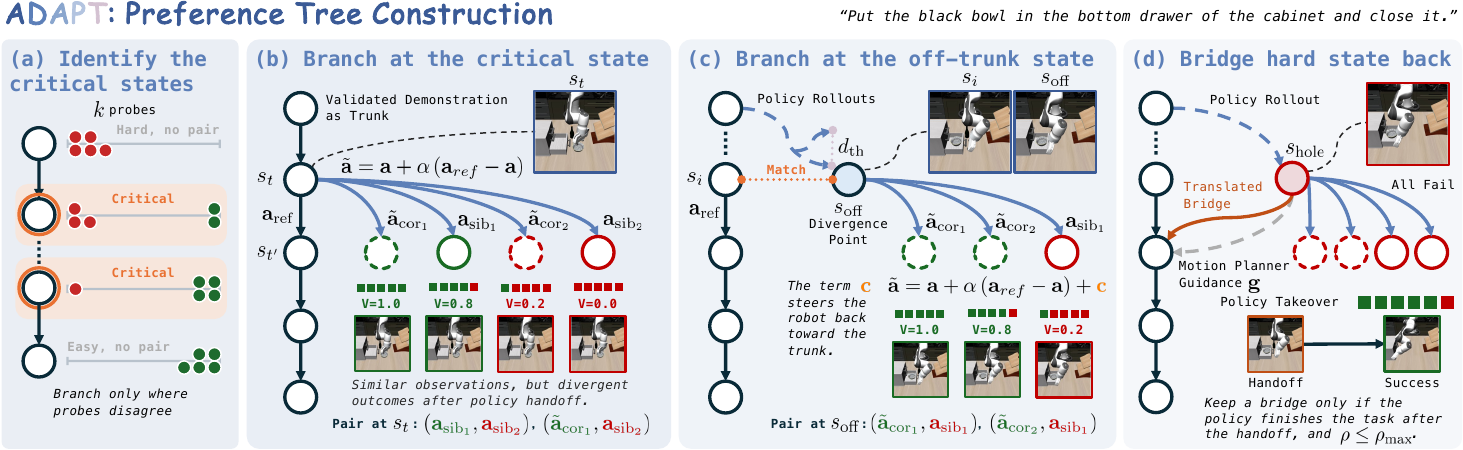}
    \caption{\textbf{ADAPT construction.} (a) We branch only at trunk states where probes disagree. (b) Sibling and corrective branches are labeled by their success rates $V$ after policy takeover. (c) Policy-visited off-trunk states are branched similarly, with a term $c$ guiding the robot back to the trunk. (d) When all branches fail, a planner-guided bridge returns to the trunk and is kept only if policy takeover succeeds.}
    \label{fig:framework}
    \end{center}
    \vspace{-0.3in}
\end{figure*}

In this section, we present ADAPT, our post-training method for VLA policies. We begin with the preliminaries (Section~\ref{sec:prelim}), followed by the detailed construction of the demonstration-anchored preference tree (Section~\ref{sec:framework}), and then we explain our training and inference procedures (Section~\ref{sec:training}). An overview of ADAPT is shown in Figure~\ref{fig:framework}.

\subsection{Preliminaries}
\label{sec:prelim}

In this work, we consider flow matching VLA policies $\pi_\theta$~\cite{lipman2023flow, intelligence2025pi, black2025pi}, although our method can be naturally extended to other types of VLA models. Such a policy maps an observation $o$ to an action chunk $\mathbf{a} \in \mathbb{R}^{H \times D}$, where $H$ is the chunk length and $D$ is the dimension of the action space. In practice, the robot executes only the first $h$ actions, i.e., replan steps, of the predicted chunk before it queries the policy again. Given an action chunk $\mathbf{a}$ and observation $o$, the flow matching loss is
\begin{gather}
    \ell_\theta(\mathbf{a} \mid o) = \mathbb{E}_{\tau, \boldsymbol{\epsilon}} \Big[ \big\| v_\theta(\mathbf{a}^{\tau}, \tau, o) - (\boldsymbol{\epsilon} - \mathbf{a}) \big\|^2 \Big],
    \label{eq:cfm} \\
    \mathbf{a}^{\tau} = \tau \boldsymbol{\epsilon} + (1 - \tau) \, \mathbf{a},
    \label{eq:noisy}
\end{gather}
where $v_\theta$ is the predicted velocity, $\boldsymbol{\epsilon}$ is Gaussian noise, and $\tau$ is the flow time. Since a flow matching policy does not provide a tractable likelihood, preference optimization uses this loss $\ell$ as a surrogate for the negative log-likelihood~\cite{wallace2024diffusion}. Therefore, given a reference policy $\pi_\text{ref}$, a preferred chunk $\mathbf{a}^w$, and a rejected chunk $\mathbf{a}^l$ at the same observation, the objective of DPO can be expressed as
\begin{gather}
    \mathcal{L}_\text{DPO}(o, \mathbf{a}^w, \mathbf{a}^l) = - \log \sigma \big( -\beta \, [ \, \delta_\theta(\mathbf{a}^w) - \delta_\theta(\mathbf{a}^l) \, ] \big),
    \label{eq:pref} \\
    \delta_\theta(\mathbf{a}) = \ell_\theta(\mathbf{a} \mid o) - \ell_\text{ref}(\mathbf{a} \mid o),
    \label{eq:delta}
\end{gather}
where $\sigma$ is the logistic function, $\beta$ is a scaling factor, and $\ell_\text{ref}$ is the loss of Eq.~\eqref{eq:cfm} under $\pi_\text{ref}$. Minimizing Eq.~\eqref{eq:pref} increases the likelihood of the preferred chunk $\mathbf{a}^w$ while decreasing that of the rejected chunk $\mathbf{a}^l$. Consequently, learning effective behaviors hinges on the reliability of the preference signal, which determines which of the two action chunks is better at a given state.   

\subsection{ADAPT Framework}
\label{sec:framework}

Trajectory-level preference assignment gives every action chunk in a rollout the same label based on the outcome of the entire rollout, making it suboptimal for learning from failures. A failed rollout may contain many correct chunks and only a few failure-inducing ones, but trajectory-level labeling cannot distinguish between them, so the correct chunks are penalized along with those actually responsible for the failure. This motivates us to evaluate each action chunk more reliably. Specifically, our method, ADAPT, evaluates each chunk by executing it and measuring how reliably the policy completes the task afterward.

Let $\pi_\text{ref}$ denote the policy before post-training, which has already been fine-tuned on a demonstration dataset $\mathcal{D}$ via behavior cloning. For a state $s$ and an action chunk $\mathbf{a}$, we define the value of $\mathbf{a}$ at $s$ as
\begin{equation}
    V(s, \mathbf{a}) = \mathbb{E}_{\pi_\text{ref}} \big[ \, R \mid s, \, a_{1:h} \, \big],
    \label{eq:value}
\end{equation}
where the robot executes the first $h$ actions $a_{1:h}$ of the chunk at $s$ and then follows $\pi_\text{ref}$, and $R \in \{0, 1\}$ indicates whether the task is completed within the time budget allowed at deployment. By evaluating different chunks from the same state and using the same reference policy for subsequent execution, their value difference measures how the executed action chunks affect the probability of task completion. We estimate the value in Eq.~\eqref{eq:value} by restoring $s$ and running $m$ independent rollouts,
\begin{gather}
    \hat{V}(s, \mathbf{a}) = \frac{1}{m} \sum_{j=1}^{m} R_j,
    \label{eq:vhat}
\end{gather}
where $R_j$ denotes the outcome of the $j$-th rollout.

To determine which states and action chunks to evaluate, ADAPT builds a tree that is anchored on a validated demonstration. For a demonstration in $\mathcal{D}$, ADAPT restores its initial state and replays its actions, and a demonstration whose replay successfully completes the task serves as the trunk of a tree. Every $h$ steps along the trunk, we store a trunk node containing the environment state and a reference chunk $\mathbf{a}_{ref} \in \mathbb{R}^{H \times D}$ formed by the next $H$ actions of the demonstration. The trunk thus provides states from which the task is known to be solvable, together with a reference action chunk at each state. The tree then branches at a set of branch states, which are the trunk nodes and additional off-trunk states introduced later. At each branch state, ADAPT forms a set of candidate chunks, evaluates each candidate using Eq.~\eqref{eq:vhat}, and turns candidates with clearly different values into preference pairs for Eq.~\eqref{eq:pref}. For states at which all candidates fail, our method can build a verified bridge back to the trunk. We describe these steps in turn.

At a branch state $s$ with reference chunk $\mathbf{a}_{ref}$, the candidate set $\mathcal{C}(s)$ consists of sibling branches $\mathcal{A}_\text{sib}(s)$, corrective branches $\mathcal{A}_\text{cor}(s)$, and the demonstration branch $\mathcal{A}_\text{demo}(s) = \{\mathbf{a}_{ref}\}$. The sibling branches $\mathcal{A}_\text{sib}(s)$ show what the policy itself would do at $s$. We sample $N$ chunks from the policy at $s$ and keep $K$ of them by farthest point sampling, so that the siblings differ from one another and cover the different behaviors of the policy at this state. However, sibling branches only capture behaviors that the policy has already learned to produce, offering limited opportunities for preference when most of these behaviors fail. To explore potentially better behaviors beyond sibling branches, we construct corrective branches $\mathcal{A}_\text{cor}(s)$ by interpolating each sibling chunk $\mathbf{a}$ toward the reference chunk,
\begin{equation}
    \tilde{\mathbf{a}} = \mathbf{a} + \alpha \, (\mathbf{a}_{ref} - \mathbf{a}),
    \label{eq:interp}
\end{equation}
with several interpolation weights $\alpha \in (0, 1)$. Such interpolation is applied only to the translational and rotational dimensions of the action chunk. Since the gripper command is binary (open or close), it is selected directly from $\mathbf{a}_{ref}$ when $\alpha \geq 0.5$ and from $\mathbf{a}$ otherwise, without interpolation. A corrective branch thus moves toward the demonstration while staying close to a chunk that the policy can produce.

In the first stage, we probe each candidate in $\mathcal{C}(s)$ with $m_1$ rollouts using Eq.~\eqref{eq:vhat}. Based on the probe results, we identify three cases. If all candidates succeed in most rollouts, the policy already exhibits reliable behavior at $s$, and no preference data is needed. If all candidates fail in most rollouts, we identify $s$ as a hole, where no preference data can be obtained from the current candidates. If some candidates succeed in most rollouts while others fail in most, the choice of action at $s$ appears to be critical to task completion, making $s$ suitable for constructing preference pairs. The probe results are used only to identify potential winners and losers, rather than to directly establish preferences. Since the candidates are selected based on noisy value estimates, directly using these estimates to form preference pairs may exaggerate the differences between winners and losers due to selection bias. We therefore use a second stage with fresh rollouts to obtain independent value estimates for preference construction. Specifically, candidates that mostly succeed in the probe are designated as winner candidates, while sibling branches that mostly fail are designated as loser candidates. Each selected candidate is then evaluated using $m_2$ new rollouts. Based exclusively on these new evaluations, a winner candidate $\mathbf{a}^w$ and a loser candidate $\mathbf{a}^l$ form a preference pair if
\begin{gather}
    \hat{V}(s, \mathbf{a}^w) \geq \theta_w, \quad
    \hat{V}(s, \mathbf{a}^l) \leq \theta_l, \\
    \hat{V}(s, \mathbf{a}^w) - \hat{V}(s, \mathbf{a}^l) \geq \gamma.
\end{gather}
where $\theta_w$ and $\theta_l$ are thresholds on the success rate and $\gamma$ is a desired margin to make the training signal significant. A winner can be a sibling, corrective, or demonstration branch, whereas a loser is always a sibling. The resulting preference pairs encourage the policy to favor better-performing behaviors over its own less successful samples. When the winner is a corrective branch, they additionally guide the policy toward the demonstrated behavior from states where its own sampled actions perform poorly.

The trunk nodes alone do not provide sufficient branch states. They only cover states along the demonstrated trajectory, whereas the policy may deviate from the demonstration at deployment, with many decisive mistakes occurring after such deviations. Therefore, ADAPT also branches at off-trunk states sampled from the previous candidate-evaluation rollouts at trunk nodes, which are generated by the policy itself. We select a total of $n_\text{off}$ off-trunk states per tree, with up to half selected as divergence points. For a candidate whose rollouts include both successes and failures, we define the divergence point of a failed rollout as its last replanning state before its end-effector pose deviate from those of every successful rollout of the same candidate by more than a threshold $d_\text{th}$. This point identifies where the failed rollout begins to diverge from successful behavior, helping localize potentially failure-inducing actions. The remaining off-trunk states are selected using farthest point sampling over the replanning states of all rollouts, encouraging coverage of the branching states.

The candidates $\mathcal{C}(s)$ at an off-trunk state are constructed in the same way as those at a trunk node, with two modifications. First, because the state is off-trunk, the reference chunk $\mathbf{a}_{ref}$ is retrieved from the nearest trunk node based on both object configurations and robot state. A demonstration branch is omitted because it would originate from a different state. Second, because the robot is displaced from the trunk at an off-trunk state, interpolating toward $\mathbf{a}_{ref}$ alone cannot compensate for this offset. 
Let $(\mathbf{p}_s, \mathbf{R}_s)$ and $(\mathbf{p}_{ref}, \mathbf{R}_{ref})$ denote the end-effector position and orientation at the off-trunk state and at the nearest trunk node. The offset between them is $\Delta_p = \mathbf{p}_{ref} - \mathbf{p}_s$ in translation and $\Delta_r = \log ( \mathbf{R}_{ref} \mathbf{R}_s^\top )$ in rotation, both expressed in the units of the action, where $\log$ maps a rotation matrix to its rotation vector. We therefore build the corrective branches at an off-trunk state as 
\begin{equation}
    \tilde{\mathbf{a}} = \mathbf{a} + \alpha \, (\mathbf{a}_{ref} - \mathbf{a}) + \mathbf{c},
    \label{eq:correction_offset}
\end{equation}
where the $k$-th action of the correction $\mathbf{c}$ is
\begin{gather}
    c_k = \frac{\lambda}{h} \left[ \Delta_p, \; \Delta_r \right], \quad k = 1, \dots, h, \\
    \lambda = \min \left( 1, \; \frac{h \, \epsilon_p}{\lVert \Delta_p \rVert}, \; \frac{h \, \epsilon_r}{\lVert \Delta_r \rVert} \right),
\end{gather}
and $c_k = \mathbf{0}$ for $k > h$. In practice, an off-trunk state may be far from the trunk, making it abrupt to compensate for the full offset within $h$ actions and potentially pushing the resulting chunk away from the policy's action distribution. We therefore bound the per-action translation and rotation corrections by $\epsilon_p$ and $\epsilon_r$, respectively, and use $\lambda$ to scale the correction to satisfy both bounds. When the offset is small, $\lambda = 1$, and the $h$ corrections together compensate for the full offset. Otherwise, they apply the largest allowed correction toward the trunk node.

ADAPT further examines failed rollouts during tree construction to identify informative states that can guide policy improvement. Specifically, it evaluates states at regular intervals along selected failed rollouts and adds an additional branching point between the last state where some candidate still succeeds reliably and the next state where no candidate does. This additional branching point helps capture the transition region where a decisive mistake may occur. Moreover, at off-trunk hole states, where none of the probed candidates successfully completes the task, ADAPT constructs a bridge, a short action sequence that returns the robot to the trunk and allows the policy to resume task execution. Bridge construction consists of three steps, including planning a guide, translating it into candidate actions that the policy could produce, and certifying a candidate through policy takeover.

Specifically, a motion planner~\cite{ratliff2009chomp} is first used to generate a guide toward a nearby trunk node that is compatible with the current state and whose demonstration branch succeeds reliably, allowing the policy to resume task execution from there. Then a closed-loop controller tracks at a speed close to that of the demonstrations. If the planned path contains fewer than $H$ actions, the planned actions are concatenated with the target's reference chunk to form the guide chunk $\mathbf{g} \in \mathbb{R}^{H \times D}$. 
Since planner actions differ from policy-generated actions in both style and timing, directly fine-tuning on them may degrade the policy~\cite{sahoo2026datafarm}. Inspired by RePaint~\cite{lugmayr2022repaint}, we perturb the guide to an intermediate flow time $\tau^\ast$ and let the policy denoise it, allowing the resulting chunk to retain the guidance from the planner while adapting to the policy's own action distribution, i.e.,
\begin{equation}
    \mathbf{x}^{\tau^\ast} = \tau^\ast \boldsymbol{\epsilon} + (1 - \tau^\ast) \, \mathbf{g},
    \quad
    \frac{d \mathbf{x}^{\tau}}{d \tau} = v_\text{ref}(\mathbf{x}^{\tau}, \tau, o),
    \label{eq:translate}
\end{equation}
where $v_\text{ref}$ is the velocity predicted by $\pi_\text{ref}$, and the flow in Eq.~\eqref{eq:translate} is integrated from $\tau = \tau^\ast$ down to $\tau = 0$. Larger values of $\tau^\ast$ produce chunks closer to ordinary policy samples, whereas smaller values preserve more of the guide. We therefore generate bridge candidates using several values of $\tau^\ast$. To measure how closely a candidate $\mathbf{a}$ aligns with the policy's action distribution, we compute its likelihood ratio
\begin{gather}
    \rho(\mathbf{a} \mid o) = \frac{\ell_\text{ref}(\mathbf{a} \mid o)}{\operatorname{median}_{i} \; \ell_\text{ref}(\mathbf{a}_\text{ref}^{(i)} \mid o)},
\end{gather}
where $\mathbf{a}_\text{ref}^{(i)} \sim \pi_\text{ref}(\cdot \mid o)$, $\ell_\text{ref}$ denotes the loss in Eq.~\eqref{eq:cfm} under $\pi_\text{ref}$, and the median is computed over fresh policy samples from the same state. A ratio of 1 indicates that the candidate has a likelihood comparable to the policy's own samples. Although motion planning targets a validated trunk state, the translated bridge is not guaranteed to reach the same state. We therefore verify bridge candidates through policy takeover. A candidate is verified if the policy successfully completes the task after taking over from the bridge. We evaluate candidates in increasing order of $\rho$ subject to a hard constraint $\rho_{\max}$ and retain the first verified candidate, selecting the one closest to the policy's learned action distribution among those that enable successful task completion. We then extract training rows from one successful takeover rollout, recording a row every $h$ steps before the handoff. Each row contains the observation and the next $H$ executed actions, comprising the remaining bridge actions followed by the policy's actions after the handoff.

In summary, each tree produces preference pairs at the states where the choice of action decides the outcome and bridge rows at the states where no candidate succeeds, and both are used to train the policy.

\subsection{Training and Inference Procedure}
\label{sec:training}

ADAPT trains the policy in two stages, updating only its LoRA adapters~\cite{hu2022lora} in both. In the first stage, we optimize the policy using the preference pairs. However, applying Eq.~\eqref{eq:pref} to entire chunks would allow the objective to distinguish winners from losers based on actions that never affected the outcome, since only the first $h$ actions of each candidate are executed before replanning. To avoid this issue, we restrict the loss to the first $h$ executed actions by defining $\delta^{(h)}_\theta(\mathbf{a}) = \ell^{(h)}_\theta(\mathbf{a} \mid o) - \ell^{(h)}_\text{ref}(\mathbf{a} \mid o)$ as the difference between the current policy's and the reference policy's flow matching losses over these actions. Let $z_i = \delta^{(h)}_\theta(\mathbf{a}^w_i) - \delta^{(h)}_\theta(\mathbf{a}^l_i)$ for pair $i$. We then minimize
\begin{equation}
    \mathcal{L}_\text{DPO} = -\, \frac{\sum_{i} w_i \log \sigma ( -\beta z_i )}{\sum_{i} w_i},
    \label{eq:dpo}
\end{equation}
where the sums are over all preference pairs in the batch. The weight $w_i$ is the inverse of the number of preference pairs sharing the state of pair $i$, preventing states that generate many pairs from dominating the objective. We estimate the expectation in Eq.~\eqref{eq:cfm} using multiple samples of $(\tau, \boldsymbol{\epsilon})$ and reuse the same samples across all loss terms within each pair to reduce the variance of their difference. During training, $\pi_\text{ref}$ remains frozen, and only $\pi_\theta$ is updated.

In the second stage, we initialize from the policy obtained in the first stage and fine-tune it using bridge rows with $\rho \leq \rho_\text{max}$. For each row, we minimize the flow matching loss, yielding
\begin{equation}
    \mathcal{L}_\text{SFT} = \mathbb{E}_{(o, \mathbf{a})} \big[ \, \ell_\theta(\mathbf{a} \mid o) \, \big].
    \label{eq:sft}
\end{equation}
Filtering by $\rho$ is essential. Despite originating from successful rollouts, we find that rows whose actions lie far from the policy distribution can harm policy performance. All hyperparameter values are provided in the appendix.

During inference, the post-trained policy operates exactly as the original policy does.
At each replanning step, it receives the current observation, generates a chunk, and executes its first $h$ actions.
The tree, the rollouts, and the bridges are used only to build the training data, so ADAPT requires no search and adds no cost at deployment.

%% file: sec/4_experiment.tex
\section{Experiments}
\label{sec:experiments}

\begin{table*}[t]
\centering
\caption{Success rates (\%) on LIBERO and LIBERO-Plus, given as the mean and the standard deviation over 10 seeds. LIBERO-Plus results are reported for each perturbation dimension and in total over all 10,030 perturbed tasks. The best result of each block is in bold.}
\label{tab:libero}\label{tab:liberoplus}
\setlength{\tabcolsep}{3pt}
\resizebox{\textwidth}{!}{%
\begin{tabular}{l ccccc|cccccccc}
\toprule
& \multicolumn{5}{c|}{LIBERO} & \multicolumn{8}{c}{LIBERO-Plus} \\
\cmidrule(lr){2-6} \cmidrule(lr){7-14}
Method & Spatial & Object & Goal & LIBERO-10 & Average & Camera & Robot & Language & Light & Background & Noise & Layout & Total \\
\midrule
\multicolumn{6}{l|}{\textit{Base policy $\pi_0$ fine-tuned on 500 demonstrations}} & \multicolumn{8}{l}{} \\
Base     & 88.3\std{1.2} & 84.9\std{1.0} & 72.9\std{1.3} & 67.4\std{1.5} & 78.36\std{0.62} & 33.7\std{0.8} & 31.5\std{0.5} & 21.8\std{0.5} & 62.0\std{1.5} & 27.1\std{1.5} & 35.7\std{0.9} & 48.1\std{0.8} & 36.6\std{0.6} \\
RFT      & 86.5\std{1.3} & 86.8\std{1.4} & 76.1\std{1.9} & 68.8\std{1.2} & 79.53\std{0.78} & 33.7\std{1.0} & 31.9\std{0.3} & 21.5\std{0.7} & 65.6\std{2.0} & 28.5\std{1.1} & 39.4\std{0.7} & 51.5\std{0.6} & 38.2\std{0.5} \\
Flat DPO & 90.1\std{0.8} & 90.7\std{1.4} & 75.0\std{1.8} & 70.0\std{1.1} & 81.44\std{0.69} & 34.5\std{0.6} & 33.0\std{0.8} & 21.4\std{0.6} & 65.6\std{1.6} & 29.7\std{1.4} & 38.3\std{1.1} & 51.5\std{0.7} & 38.5\std{0.6} \\
TPO      & 88.2\std{1.3} & 84.9\std{1.8} & 75.9\std{1.3} & 67.2\std{1.7} & 79.06\std{0.84} & 33.4\std{0.8} & 31.7\std{0.7} & 21.6\std{0.8} & 63.2\std{1.6} & 26.7\std{1.3} & 35.6\std{1.1} & 49.4\std{0.8} & 36.8\std{0.5} \\
FlowPRO  & 89.3\std{1.5} & 85.4\std{1.6} & 73.4\std{1.1} & 67.4\std{1.4} & 78.86\std{0.94} & 33.9\std{1.0} & 32.1\std{1.0} & 22.0\std{0.6} & 61.9\std{2.3} & 28.0\std{1.6} & 35.7\std{0.8} & 49.2\std{0.8} & 37.0\std{0.5} \\
RedFlow  & 88.2\std{0.7} & 84.2\std{1.2} & 76.2\std{1.1} & 67.1\std{1.4} & 78.96\std{0.57} & 38.9\std{0.9} & 28.9\std{0.7} & 22.3\std{1.0} & 65.2\std{1.1} & 33.0\std{1.3} & 48.2\std{1.1} & 53.2\std{0.9} & 40.8\std{0.5} \\
GRPO     & 88.4\std{1.9} & 87.6\std{1.6} & 74.3\std{1.3} & 70.8\std{1.5} & 80.25\std{0.89} & 34.4\std{0.8} & 32.3\std{0.6} & 21.7\std{0.5} & 65.1\std{2.0} & 27.2\std{1.3} & 36.4\std{0.9} & 50.0\std{0.9} & 37.6\std{0.5} \\
\rowcolor{adaptbg}
ADAPT    & \textbf{93.2}\std{1.2} & \textbf{93.1}\std{1.3} & \textbf{84.0}\std{0.9} & \textbf{80.6}\std{1.6} & \textbf{87.75}\std{0.67} & \textbf{40.7}\std{1.8} & \textbf{43.3}\std{0.8} & \textbf{24.9}\std{0.9} & \textbf{79.3}\std{1.4} & \textbf{40.8}\std{1.1} & \textbf{49.0}\std{0.9} & \textbf{60.5}\std{1.0} & \textbf{47.4}\std{0.6} \\
\midrule
\multicolumn{6}{l|}{\textit{Base policy $\pi_{0.5}$ fine-tuned on 150 demonstrations}} & \multicolumn{8}{l}{} \\
Base     & 89.8\std{0.9} & 73.0\std{1.1} & 84.8\std{1.0} & 76.2\std{1.4} & 80.94\std{0.72} & 45.4\std{1.2} & 55.1\std{0.9} & 62.1\std{1.1} & 75.6\std{1.2} & 76.0\std{1.0} & 47.9\std{1.0} & 62.2\std{0.8} & 59.1\std{0.5} \\
RFT      & 91.0\std{1.2} & 73.3\std{1.4} & \textbf{90.4}\std{1.2} & 80.9\std{1.4} & 83.91\std{0.84} & 46.5\std{1.3} & 56.0\std{1.0} & 62.9\std{1.5} & 77.7\std{1.7} & 74.9\std{1.9} & 51.1\std{0.8} & 64.6\std{0.9} & 60.6\std{0.7} \\
Flat DPO & 89.0\std{1.4} & 73.4\std{1.6} & 83.7\std{1.1} & 78.6\std{1.2} & 81.18\std{0.64} & 44.3\std{0.8} & 54.9\std{0.8} & 61.2\std{0.7} & 75.7\std{1.5} & 75.7\std{1.1} & 47.2\std{0.7} & 62.5\std{0.8} & 58.7\std{0.6} \\
TPO      & 90.8\std{1.5} & 75.1\std{1.3} & 85.2\std{1.4} & 77.6\std{1.3} & 82.15\std{0.73} & 45.6\std{1.3} & 56.6\std{0.9} & 62.9\std{0.9} & 77.9\std{0.7} & 77.3\std{1.3} & 48.0\std{1.1} & 63.8\std{0.9} & 60.2\std{0.6} \\
FlowPRO  & 90.3\std{1.1} & 74.1\std{1.2} & 84.7\std{1.1} & 78.3\std{1.6} & 81.84\std{0.64} & 45.4\std{0.8} & 55.4\std{0.8} & 62.4\std{0.9} & 76.8\std{0.9} & 77.2\std{1.6} & 48.3\std{1.1} & 63.4\std{0.6} & 59.7\std{0.5} \\
RedFlow  & 91.7\std{0.9} & 63.6\std{1.3} & 85.2\std{1.0} & 73.0\std{1.6} & 78.38\std{0.76} & 49.2\std{0.7} & 51.5\std{0.9} & 59.4\std{1.2} & 70.6\std{1.1} & 70.3\std{1.3} & \textbf{56.8}\std{0.8} & 60.2\std{0.9} & 58.7\std{0.6} \\
GRPO     & 90.9\std{1.2} & 74.5\std{2.1} & 84.3\std{1.7} & 77.1\std{1.3} & 81.71\std{0.81} & 44.9\std{0.5} & 55.1\std{0.7} & 62.7\std{1.0} & 75.5\std{1.0} & 76.8\std{1.5} & 47.7\std{0.9} & 62.8\std{0.6} & 59.3\std{0.4} \\
\rowcolor{adaptbg}
ADAPT    & \textbf{95.8}\std{0.7} & \textbf{86.8}\std{1.2} & 89.1\std{1.2} & \textbf{90.8}\std{0.7} & \textbf{90.61}\std{0.56} & \textbf{51.9}\std{0.9} & \textbf{61.0}\std{0.7} & \textbf{66.5}\std{1.0} & \textbf{85.6}\std{1.5} & \textbf{82.6}\std{1.1} & 53.0\std{0.7} & \textbf{71.1}\std{1.0} & \textbf{65.8}\std{0.4} \\
\bottomrule
\end{tabular}}
\end{table*}

\subsection{Experimental Setup}
\label{sec:setup}

\textbf{Benchmarks.}

We evaluate ADAPT on the LIBERO~\cite{liu2023libero} and LIBERO-Plus~\cite{fei2025libero} benchmarks against existing preference-based post-training methods. LIBERO contains four task suites, i.e., Spatial, Object, Goal, and LIBERO-10, with 10 tasks each. Since recent VLA models achieve near-saturated success rates on the standard benchmark, we fine-tune the base policies using only a small subset of the available demonstrations. This provides a more challenging starting point for evaluating the improvements brought by post-training.

LIBERO-Plus extends LIBERO with controlled perturbations across seven dimensions, including camera viewpoints, robot initial states, language instructions, lighting, background textures, sensor noise, and object layouts. It contains 10,030 perturbed instances, each evaluated once. Importantly, none of the compared methods uses demonstrations collected from perturbed scenes or data from LIBERO-Plus for training or post-training, allowing us to assess whether improvements learned on LIBERO generalize to unseen environmental variations.

\textbf{Base policies.}
We study two flow-based VLA policies: $\pi_0$~\cite{black2025pi}, which predicts action chunks of length $H=50$, and $\pi_{0.5}$~\cite{intelligence2025pi}, with $H=10$. We fine-tune each policy using LoRA for 15k steps with a batch size of 64 and image resolution of $256 \times 256$. The resulting policies serve as the reference policies $\pi_\text{ref}$ for post-training. For $\pi_0$, we use 500 demonstrations (25\% of the full LIBERO training dataset), with 10 demonstrations per task for Spatial, Object, and Goal, and 20 per task for LIBERO-10. For $\pi_{0.5}$, we use 150 demonstrations (7.5\% of the full dataset), with 3 demonstrations per task for Spatial, Object, and Goal, and 6 per task for LIBERO-10. With these amounts of training data, the two resulting policies achieve comparable average success rates of 78.4\% and 80.9\%, respectively, leaving substantial room for improvement through post-training.

\textbf{Implementation details.}
We construct one tree from each demonstration used to train the base policy. All candidates and rollouts are generated autonomously by the base policy, without human intervention. This yields 25,362 preference pairs for $\pi_0$ and 8,262 for $\pi_{0.5}$. We train DPO on these pairs in the first stage, followed by SFT on bridge rows that pass the likelihood filter in the second stage. The latter comprises 2,438 rows for $\pi_0$ and 384 for $\pi_{0.5}$, with $\rho=4$ for both. Further details are provided in the appendix.

\textbf{Baselines.}
We compare ADAPT with six post-training methods in this study:
\begin{itemize}
    \item \textbf{Rejection sampling Fine-Tuning (RFT)}~\cite{yuan2023rft} fine-tunes the policy on successful policy rollouts mixed with original demonstrations, over two rounds.
    \item \textbf{TPO}~\cite{zhang2026grape} applies a trajectory-wise preference objective to pairs of successful and failed rollouts starting from the same initial state. We use the regularized formulation from~\cite{wu2026flowpro}, which provides more stable training process.
    \item \textbf{FlowPRO}~\cite{wu2026flowpro} constructs per-state preferences from teleoperated corrections. We replace each correction with a successful policy rollout from the same initial state, retaining the original data construction and training  recipe.
    \item \textbf{RedFlow}~\cite{yan2026redflow} redirects low-quality action chunks toward better ones retrieved from similar contexts in other rollouts. We follow the original experimental settings and train a separate model for each task suite.
    \item \textbf{Flat DPO} uses the same preference objective as ADAPT but constructs pairs from plain rollouts rather than a tree. Following~\cite{yan2026redflow}, it pairs each low-scoring chunk with the most similar high-scoring chunk from another rollout, assigning the pair to the state of the low-scoring chunk.
    \item \textbf{GRPO}~\cite{shao2024deepseekmath} is an on-policy RL baseline. At each iteration, the policy collects several rollouts from each start state and scores each rollout against the others from the same state. The flow policy is updated with a clipped likelihood-ratio objective~\cite{mcallister2025fpo} for four iterations.
\end{itemize}
Every baseline starts from the same base policy as ADAPT, uses only the demonstrations and initial states available during base policy training, and collects its own rollouts. We tune the main hyperparameters of each baseline and report the best results we obtain.

\textbf{Evaluation.}
We repeat every evaluation with 10 random seeds and report the mean and the standard deviation of the success rate over the seeds.

\subsection{Results on LIBERO}
\label{sec:libero}

\begin{figure*}[t]
\centering
\includegraphics[width=0.95\textwidth]{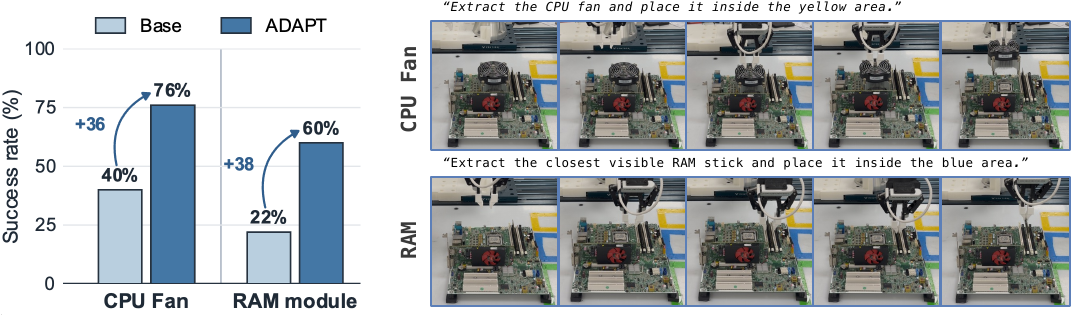}
\caption{\textbf{Real-robot e-waste disassembly with a UR5e arm.} \textit{Left:}
ADAPT raises the success rate of the base policy by 36 and 38 points on CPU fan
and RAM module removal. \textit{Right:} Successful rollouts of the ADAPT policy on both tasks.}
\label{fig:real}
\vspace{-0.2in}
\end{figure*}

The LIBERO columns of Table~\ref{tab:libero} report the results on the four LIBERO suites. ADAPT raises the average success rate of $\pi_0$ from 78.4\% to 87.8\% and that of $\pi_{0.5}$ from 80.9\% to 90.6\%. It is the best method on every suite except Goal with $\pi_{0.5}$, where RFT is 1.3 points higher. The gains are largest on the suites where the base policy is weakest. For $\pi_0$, ADAPT reaches 13.2 points on LIBERO-10 and 11.1 points on Goal, and for $\pi_{0.5}$, it reaches 14.6 points on LIBERO-10 and 13.8 points on Object.

The baselines improve the base policy far less. The best of them gains 3.1 points with $\pi_0$ (Flat DPO) and 3.0 points with $\pi_{0.5}$ (RFT). TPO, FlowPRO, and GRPO stay within 2 points of the base policy, and RedFlow falls below it with $\pi_{0.5}$ because its success rate on Object drops from 73.0\% to 63.6\%. The comparison with Flat DPO is the most direct one, since it uses the same preference objective as the first stage of ADAPT and differs in how the pairs are built. It gains 3.1 and 0.2 points for $\pi_0$ and $\pi_{0.5}$, respectively, far less than ADAPT. The preference objective alone therefore does not explain the improvement. What matters is how the preference pairs are built, namely comparing candidates at exactly the same state, labeling them by measured success rates, and adding corrective branches.

\subsection{Robustness on LIBERO-Plus}
\label{sec:liberoplus}

The LIBERO-Plus columns of Table~\ref{tab:libero} report the results under perturbations that never appear during data collection. ADAPT raises the total success rate of $\pi_0$ from 36.6\% to 47.4\% and that of $\pi_{0.5}$ from 59.1\% to 65.8\%, and it improves every perturbation dimension for both policies. For $\pi_0$ the gain of 10.8 points is even larger than its gain of 9.4 points on LIBERO, although no perturbed scene was used to build the trees. For both policies, the gain is largest under lighting changes and smallest under language perturbations. Among the baselines, RedFlow achieves the largest improvement with $\pi_0$, gaining 4.2 percentage points, primarily under sensor noise. With $\pi_{0.5}$ it gains under sensor noise and camera viewpoint changes, by 8.9 and 3.8 points, but it loses on the other five dimensions, and its total falls 0.4 points below the base policy. Its performance under sensor noise with $\pi_{0.5}$ is the only case in the table where a baseline outperforms ADAPT. The remaining baselines achieve gains of at most 1.9 points with $\pi_0$ and 1.5 points with $\pi_{0.5}$. These results suggest that the preference pairs help the policy avoid mistakes and recover from deviations, and that the gains carry over to unseen perturbations.

\subsection{Real-Robot Experiments}
\label{sec:real_robot}

Recovering valuable components from discarded electronics is labor intensive and difficult to automate due to uncertainties in component configurations, positioning, and interaction conditions. Vision-language-action (VLA) models offer a promising approach to this challenge by enabling robots to adapt their actions to visual observations and varying task conditions~\cite{tian2026redefine}. We follow the setup of~\cite{liu2026pacer}, in which a UR5e arm removes components from a desktop motherboard. The policy moves the gripper to a target pose, from which a fixed skill executes the removal. A trial is considered successful if the target pose is reached. We consider two tasks: CPU fan removal and RAM module removal. The base policy is $\pi_{0.5}$, fine-tuned on 60 teleoperated demonstrations per task. We collect 4 trees for CPU fan removal and 3 for RAM module removal, then fine-tune the policy on the resulting preference pairs. For each task, we evaluate both the base policy and ADAPT on 50 cases, and show the results in Figure~\ref{fig:real}.

%% file: sec/5_conclusion.tex
\section{Conclusion}

We presented ADAPT, a post-training method for VLA policies that learns from preferences between action chunks evaluated at the same state. ADAPT grows a tree from each demonstration. At states along the demonstration and at states the policy reaches when it drifts away, ADAPT executes several candidate action chunks, lets the policy complete the task from each of them, and labels each candidate by its measured success rate. This converts sparse task outcomes into action-level preference pairs with clear credit assignment. At states where the policy rarely succeeds, ADAPT constructs bridges back to the demonstration, validates them through policy takeover, and retains only those that remain close to the policy's action distribution. The policy is then optimized using DPO on the collected preference pairs, followed by SFT on the validated bridges.

We evaluate ADAPT on LIBERO, LIBERO-Plus, and real-world robot manipulation tasks. ADAPT consistently outperforms the baseline methods across these benchmarks. Since the tree is used only to construct training data, the resulting policy retains the original inference procedure without additional deployment cost.

%% file: sec/X_suppl.tex
\clearpage
\setcounter{page}{1}
\maketitlesupplementary

\section{Implementation Details}

This section gives the settings that the main text leaves out.
A setting applies to both policies unless stated otherwise.

\textbf{Base policies.}
We use the public implementation and the released base checkpoints of $\pi_0$~\cite{black2025pi} and $\pi_{0.5}$~\cite{intelligence2025pi}.
Both policies receive a third-person image and a wrist image of 256 $\times$ 256 pixels together with the robot state, and they output 7-dimensional end-effector actions.
The chunk length is $H = 50$ for $\pi_0$ and $H = 10$ for $\pi_{0.5}$, following the default settings in the official OpenPI configurations.
Both policies sample a chunk with 10 denoising steps and execute its first $h = 5$ actions before they replan.
They are fine-tuned on the demonstrations with the LoRA configuration of this implementation, which adds adapters of rank 16 to the vision-language backbone and of rank 32 to the action expert and keeps the vision encoder trainable.
Training runs for 15k steps with a batch size of 64, AdamW, and gradient clipping at 1.0.
For $\pi_0$ the learning rate warms up to $2.5 \times 10^{-5}$ over 1k steps and then follows a cosine decay to $2.5 \times 10^{-6}$.
For $\pi_{0.5}$ it warms up to $5 \times 10^{-5}$ over 10k steps and then stays constant, which is the default schedule of the implementation.
After fine-tuning, we merge the adapters into the weights and use the merged policy as $\pi_\text{ref}$.
The time budget $T$ for each rollout during inference is the one that the benchmark uses. A rollout that starts at step $t$ of a demonstration runs for at most $\max(T - t, 50)$ steps.

\textbf{Branch states.}
ADAPT builds a tree from every demonstration whose replay completes the task, which gives 477 trees from the 500 demonstrations of $\pi_0$ and 141 trees from the 150 demonstrations of $\pi_{0.5}$.
Each tree has $n_\text{off} = 48$ off-trunk states, and up to 24 of them are divergence points.
The divergence threshold is $d_\text{th} = 2$\,cm, and it is applied to the Euclidean distance over the end-effector position and the opening width of the gripper.
The other off-trunk states are chosen by farthest point sampling from 3 evenly spaced replanning states of every rollout.
In each step, this sampling picks the state with the highest score, which is its distance to the closest state that is already chosen plus 0.5 times its distance to the trunk.
One fifth of these states is taken from failed rollouts and the rest from successful rollouts.
In addition, ADAPT follows up to 8 failed rollouts per tree.
Along each of them, it evaluates one of every 10 replanning states, i.e., one state per 50 steps, spread evenly over the rollout, with at least 3 and at most 10 states per rollout.

\textbf{Candidate branches.}
The policy samples $N = 32$ chunks at a state, from which $K = 4$ sibling branches are chosen via farthest point sampling.
The interpolation weights are $\alpha_1 = 0.4$ and $\alpha_2 = 0.8$, so each sibling branch gives two corrective branches.
A trunk node therefore has 13 candidates, i.e., 4 sibling branches, 8 corrective branches, and the demonstration branch, and an off-trunk state with a compatible trunk node has 12.
A trunk node is compatible with a state if every movable object lies within 3\,cm of its position at that state and the robot holds the same object.
States without a compatible trunk node and states along failed rollouts receive 8 sibling branches.

\textbf{Preference labeling.}
Each candidate is probed with $m_1 = 10$ rollouts.
They are run in two blocks of 7 and 3, and the second block is skipped when the first 7 rollouts all succeed or all fail, since the remaining 3 rollouts can no longer move the success rate across any threshold.
A state produces no data if every candidate reaches a success rate of 0.7, and it is a hole if every candidate stays at or below 0.3.
A candidate with a probe success rate of at least 0.6 becomes a winner candidate, and a sibling branch with a probe success rate of at most 0.4 becomes a loser candidate.
If a state has both a winner candidate and a loser candidate, each of them is evaluated again with $m_2 = 20$ new rollouts.
Using only these new rollouts, a pair is kept if the success rate of the winner is at least 0.5, that of the loser is at most 0.5, and the two differ by at least 0.4.

\textbf{Verified bridges.}
As targets of a bridge, ADAPT tries the 3 closest compatible trunk nodes whose demonstration branch has a probe success rate of at least 0.5, one after another.
The planned path to a target is tracked with commands of at most 1.75\,cm and 0.125\,rad per step for at most 120 steps, and at most the first $H$ of these actions enter the guide chunk.
ADAPT then generates 10 candidates from the guide.
Four candidates follow the translation with $\tau^\ast \in \{0.7, 0.6, 0.5, 0.4\}$ and keep the gripper command of the guide.
Four further candidates use $\tau^\ast \in \{0.7, 0.5\}$ with 2 noise draws each, leave the gripper command to the policy.
The last two candidates are plain samples of the policy.
The candidates are tested in increasing order of $\rho$, which is computed over the bridge actions with 4 policy samples and 16 samples of $(\tau, \boldsymbol{\epsilon})$.
In a test, the robot executes the bridge actions of the candidate, rounded up to a multiple of 10 actions, and then the policy takes over with the remaining time budget.
A candidate is dropped if its first 3 rollouts all fail, it passes if at least 7 of 10 rollouts succeed, and it is verified if at least 7 of 10 fresh rollouts succeed as well.
The executed part is then shortened in steps of 10 actions as long as the candidate still passes, so that control returns to the policy as early as possible.

\begin{table*}[htbp]
\centering
\caption{Contribution of the two training stages ($\pi_0$) on LIBERO.}
\label{tab:stages}
\small
\setlength{\tabcolsep}{2.5pt}
\begin{tabular}{lccccc}
\toprule
Method & Spatial & Object & Goal & LIBERO-10 & Average \\
\midrule
Base                        & 88.3\std{1.2} & 84.9\std{1.0} & 72.9\std{1.3} & 67.4\std{1.5} & 78.36\std{0.62} \\
First stage only (DPO)                 & 91.0\std{0.9} & 93.1\std{1.3} & 82.7\std{0.8} & 77.6\std{1.1} & 86.11\std{0.45}\\
Second stage only (SFT)          & 92.9\std{0.7} & 90.0\std{1.2} & 79.2\std{1.8} & 76.0\std{2.1} & 84.53\std{0.56} \\
Both stages (ADAPT)  & 93.2\std{1.2} & 93.1\std{1.3} & 84.0\std{0.9} & 80.6\std{1.6} & 87.75\std{0.67} \\
\bottomrule
\end{tabular}
\end{table*}

\begin{table*}[htbp]
\centering
\caption{Ablation Study on Components of the first stage ($\pi_0$, LIBERO)}
\label{tab:components}
\small
\setlength{\tabcolsep}{2.5pt}
\begin{tabular}{lrccccc}
\toprule
Setting & Pairs & Spatial & Object & Goal & LIBERO-10 & Average \\
\midrule
Full first stage                  & 25,362 & 91.0\std{0.9} & 93.1\std{1.3} & 82.7\std{0.8} & 77.6\std{1.1} & 86.11\std{0.45} \\
\midrule
Trunk nodes only                  &  3,347 & 90.4\std{1.4} & 91.5\std{1.3} & 79.9\std{1.4} & 70.5\std{0.9} & 83.09\std{0.59} \\
No off-trunk states               &  9,012 & 90.8\std{1.5} & 92.8\std{1.3} & 82.4\std{1.0} & 75.3\std{1.4} & 85.31\std{0.61} \\
No states along failed rollouts   & 19,697 & 89.7\std{1.1} & 91.1\std{1.6} & 82.2\std{1.3} & 74.9\std{1.0} & 84.50\std{0.95} \\
Sibling winners only              & 13,842 & 91.1\std{1.2} & 91.9\std{1.2} & 82.2\std{1.5} & 74.2\std{1.3} & 84.82\std{0.75} \\
Random subset of this size        & 13,842 & 90.5\std{1.4} & 92.7\std{1.3} & 82.3\std{1.0} & 76.7\std{1.0} & 85.55\std{0.74} \\
\bottomrule
\end{tabular}
\end{table*}

\textbf{Post-training.}
Each stage adds fresh LoRA adapters of the same ranks to the merged policy and updates only these adapters, so the vision encoder stays fixed.
One factor of every adapter starts at zero, so the policy equals $\pi_\text{ref}$ before the first update, and the loss under $\pi_\text{ref}$ is computed by switching the adapters off.
After the first stage we merge the adapters, and the second stage starts from the merged policy with fresh adapters.
Both stages use AdamW with a weight decay of $10^{-4}$, a batch size of 16, and gradient clipping at 1.0.
The learning rate warms up over the first 5\% of the updates and then follows a cosine decay to 10\% of its peak, which is $6 \times 10^{-6}$ in the first stage and $1 \times10^{-5}$ in the second stage.
The first stage uses $\beta = 1600$ and $M = 4$, and it runs for 2 epochs for $\pi_0$ and for 48 epochs for $\pi_{0.5}$ for convergence.
The $M$ samples of $(\tau, \boldsymbol{\epsilon})$ are stratified over the quantile bins of the time distribution of the policy, and the four loss terms of a pair also share one image augmentation.
The second stage keeps the bridge rows with $\rho \leq \rho_\text{max} = 4$ and runs for one epoch.

\textbf{Training data.}
The trees of $\pi_0$ yield 25,362 preference pairs at 3,611 branch states, and those of $\pi_{0.5}$ yield 8,262 pairs at 1,060 branch states.
These pairs come from 442 of the 477 trees of $\pi_0$ and from 130 of the 141 trees of $\pi_{0.5}$.
For $\pi_0$, 3,347 pairs come from trunk nodes, 16,350 from the $n_\text{off}$ selected off-trunk states, and 5,665 from the states along the examined failed rollouts.
For $\pi_{0.5}$, these numbers are 927, 5,460, and 1,875.
The winner is a sibling branch in 13,842 pairs of $\pi_0$, a corrective branch in 11,061 pairs, and the demonstration branch in 459 pairs.
For $\pi_{0.5}$, these numbers are 4,586, 3,563, and 113.
ADAPT is trained on the 2,438 and 384 bridge rows that pass the likelihood filter in the second training stage.

\textbf{Evaluation.}
Each model is evaluated using 10 random seeds ($7, 14, 21, 28, 35, 42, 49, 56, 63, 70$) to obtain statistically reliable results.

\textbf{Compute.}
The trees are built on NVIDIA A100 GPUs, where one GPU serves the policy for one tree and 12 simulator processes run its rollouts in parallel.
Every training run uses a single NVIDIA H200 GPU.

\section{Ablation Studies}
\label{sec:ablation}

All ablations use $\pi_0$, and every entry is the mean and the standard deviation over the same 10 seeds used in the paper on LIBERO unless stated otherwise.

\textbf{Contribution of the two stages.}
Table~\ref{tab:stages} evaluates each training stage alone and both together.
Either stage alone improves the base policy by a large margin.
The first stage, which trains on the preference pairs, raises the average success rate from 78.4\% to 86.1\%.
The second stage, applied directly to the base policy with the same bridge rows, raises it to 84.5\%.
Both results are higher than every baseline in Table~\ref{tab:libero}.
The two stages also complement each other.
The preference pairs help most on Object and Goal, where the first stage alone is 3.1 and 3.5 points above the second stage alone, whereas the bridge rows help most on Spatial, where the second stage alone is 1.9 points higher.
With both stages, ADAPT reaches 87.8\%, which is 1.6 points above the first stage alone and 3.2 points above the second stage alone, and it is the best or tied for the best on every suite.

\begin{table*}[htbp]
\centering
\caption{Effect of the likelihood threshold $\rho_\text{max}$ on the second stage ($\pi_0$, LIBERO).}
\label{tab:filter}
\small
\setlength{\tabcolsep}{3.5pt}
\begin{tabular}{lrccccc}
\toprule
$\rho_\text{max}$ & Rows & Spatial & Object & Goal & LIBERO-10 & Average \\
\midrule
First stage only & 0     & 91.0\std{0.9} & 93.1\std{1.3} & 82.7\std{0.8} & 77.6\std{1.1} & 86.11\std{0.45} \\
2                & 1,128 & 92.5\std{0.9} & \textbf{93.5}\std{0.9} & 83.2\std{1.1} & 78.8\std{1.7} & 87.00\std{0.55} \\
4                & 2,438 & \textbf{93.2}\std{1.2} & 93.1\std{1.3} & \textbf{84.0}\std{0.9} & \textbf{80.6}\std{1.6} & \textbf{87.75}\std{0.67} \\
8                & 4,297 & 86.2\std{1.3} & 87.0\std{1.3} & 75.7\std{1.1} & 74.6\std{1.8} & 80.86\std{0.67} \\
16               & 6,112 & 68.7\std{2.2} & 66.1\std{1.5} & 57.4\std{1.2} & 59.6\std{2.1} & 62.94\std{1.00} \\
No filter        & 8,668 & 17.5\std{1.6} & 17.0\std{1.8} & 24.8\std{2.0} & 10.6\std{1.5} & 17.50\std{0.64} \\
\bottomrule
\end{tabular}
\end{table*}

\textbf{Branch states and candidate branches.}
Table~\ref{tab:components} removes parts of the tree from the first stage (DPO).
With the pairs from the trunk nodes alone, the success rate is 83.1\%, which is 3.0 points below the full first stage, and the loss is largest on LIBERO-10 with 7.1 points.
Branching along the demonstration alone is thus not sufficient, in particular for long tasks.
Both kinds of states off the trunk contribute.
Removing the selected off-trunk states costs 0.8 points, and removing the states along failed rollouts costs 1.6 points, although the latter provide only about one third as many pairs.
The states on the way to a failure are therefore the most informative ones.
To test the corrective branches, we keep only the pairs whose winner is a sibling branch and compare them with a random subset of the same size.
Without the corrective winners, the success rate is 1.3 points lower and 3.4 points lower on LIBERO-10 than the full first stage, so the corrective branches matter most on long tasks.

\textbf{Likelihood filter.}
Table~\ref{tab:filter} varies the threshold $\rho_\text{max}$ of the second stage, starting from the same first-stage model.
Every row in this comparison comes from a bridge that was verified by policy takeover.
With $\rho_\text{max} = 4$ the second stage improves the first-stage model by 1.6 points.
With $\rho_\text{max} = 8$ it lowers the success rate to 80.9\%, which is 5.3 points below the first-stage model, and without a filter the policy collapses.
Successful execution is therefore not sufficient for a correction to be useful as supervision.
The correction must also stay close to the action distribution of the policy.

\textbf{Number of trees.}
Table~\ref{tab:trees} trains ADAPT on subsets of the trees.
Of the 477 trees, 442 yield at least one pair, and the subsets are drawn from these with the same share for every task.
The amount of data grows in proportion to the number of trees, with about 57 pairs and 5 to 6 bridge rows per tree.
ADAPT is already effective with few trees.
With 40 trees, i.e., 9\% of the full set, the first stage reaches 82.9\%, which is higher than every baseline in Table~\ref{tab:libero} and recovers 59\% of the gain of the full first stage.
With 100 trees it recovers 76\% of this gain.
Beyond that, the success rate keeps rising with the number of trees, by about 0.9 points per doubling for the first stage, and it shows no clear saturation at the full set, which suggests that trees from more demonstrations would improve the policy further.
The second stage benefits most from the larger sets.
It adds 0.3 to 1.1 points with up to 215 trees and 1.2 and 1.6 points with 343 and 442 trees, where 1,857 and 2,438 bridge rows are available.
Although the trees are independent of each other and can be built in parallel, the total cost of tree construction scales with their number, so these results also show that this cost can be reduced several times at a moderate loss in success rate.

\begin{table}[htbp]
\centering
\caption{Effect of the number of trees ($\pi_0$, LIBERO average). Bridge rows are those with $\rho \leq 4$.}
\label{tab:trees}
\small
\setlength{\tabcolsep}{4pt}
\begin{tabular}{lrrcc}
\toprule
Trees & Pairs & Bridge rows & First stage & Both stages \\
\midrule
40              &  2,394 &   200 & 82.92\std{0.69} & 83.19\std{0.57} \\
73              &  4,107 &   413 & 84.14\std{0.79} & 85.21\std{0.73} \\
100             &  5,646 &   504 & 84.23\std{0.72} & 84.65\std{0.54} \\
159             &  9,095 &   958 & 84.29\std{0.78} & 85.27\std{0.58} \\
215             & 12,092 & 1,103 & 85.05\std{0.65} & 85.34\std{0.54} \\
343             & 19,441 & 1,857 & 85.84\std{0.43} & 87.03\std{0.28} \\
442 (all)       & 25,362 & 2,438 & 86.11\std{0.45} & 87.75\std{0.67} \\
\bottomrule
\end{tabular}
\end{table}

\textbf{Sensitivity of the first stage.}
Table~\ref{tab:sensitivity} varies the scaling factor $\beta$ and the number of epochs of the first stage.
With $\beta = 1600$, the success rate stays between 85.3\% and 86.1\% from 1 to 8 epochs, so the first stage is not sensitive to the length of training.
With $\beta = 400$, the success rate is about 3 points lower for up to 3 epochs and then falls with longer training, to 75.2\% after 8 epochs, which is below the base policy.
With $\beta = 100$, the policy degrades already within the first epoch and reaches only 66.4\%.
The reason is that $\beta$ sets the margin at which a pair stops contributing to the training.
With a large $\beta$, a pair stops producing a gradient as soon as its winner and loser are separated by a small margin, so the training limits itself and additional epochs do not move the policy much further.
With a small $\beta$, almost all pairs keep producing gradients throughout training.
Since the loss of the winners can hardly decrease any further, the margin can only keep growing by raising the loss of the losers, which are samples of the policy itself.
A small $\beta$ thus pushes the policy further and further away from its own behavior, and a large $\beta$ is important because it keeps the policy close to $\pi_\text{ref}$ while the preferences are learned.

\begin{table*}[htbp]
\centering
\caption{Sensitivity of the first stage to the scaling factor $\beta$ and the number of epochs ($\pi_0$, LIBERO). ADAPT uses $\beta = 1600$ and 2 epochs.}
\label{tab:sensitivity}
\small
\setlength{\tabcolsep}{3.5pt}
\begin{tabular}{rrccccc}
\toprule
$\beta$ & Epochs & Spatial & Object & Goal & LIBERO-10 & Average \\
\midrule
 100 & 1 & 76.1\std{1.3} & 81.6\std{1.2} & 64.4\std{1.5} & 43.4\std{2.3} & 66.39\std{0.65} \\
 100 & 2 & 69.2\std{1.0} & 79.6\std{0.9} & 63.3\std{1.6} & 42.1\std{1.2} & 63.57\std{0.61} \\
\midrule
 400 & 1 & 89.5\std{1.5} & 91.4\std{0.9} & 79.5\std{0.8} & 71.3\std{1.1} & 82.93\std{0.47} \\
 400 & 2 & 88.5\std{1.6} & 91.5\std{0.6} & 79.6\std{2.0} & 72.6\std{1.8} & 83.05\std{1.00} \\
 400 & 3 & 89.1\std{0.7} & 91.3\std{0.6} & 79.0\std{1.4} & 70.2\std{1.5} & 82.40\std{0.43} \\
 400 & 5 & 85.0\std{0.7} & 90.0\std{1.5} & 76.4\std{1.6} & 65.6\std{1.0} & 79.22\std{0.66} \\
 400 & 8 & 83.1\std{1.2} & 84.9\std{1.5} & 71.6\std{1.1} & 61.0\std{1.6} & 75.16\std{0.59} \\
\midrule
1600 & 1 & 91.0\std{0.5} & 93.3\std{0.7} & 82.1\std{1.0} & 75.5\std{1.0} & 85.45\std{0.19} \\
1600 & 2 & 91.0\std{0.9} & 93.1\std{1.3} & 82.7\std{0.8} & 77.6\std{1.1} & 86.11\std{0.45} \\
1600 & 3 & 90.5\std{1.5} & 92.4\std{1.0} & 81.1\std{0.7} & 77.3\std{1.0} & 85.31\std{0.35} \\
1600 & 5 & 90.3\std{1.0} & 92.8\std{1.0} & 81.9\std{1.8} & 77.7\std{1.3} & 85.69\std{0.77} \\
1600 & 8 & 90.0\std{0.9} & 93.1\std{1.0} & 81.9\std{2.6} & 78.2\std{1.9} & 85.81\std{0.78} \\
\bottomrule
\end{tabular}
\end{table*}

\section{Real-World Experiment Details}
\label{sec:real_details}

\textbf{Setup.}
The robot we used in this study is a UR5e arm with a Robotiq 2F-85 gripper that carries a custom extension for desktop disassembly, observed by a fixed OAK-D Pro side camera and an Intel RealSense D435i wrist camera.
Both images are resized to 224 $\times$ 224 pixels.
The base policy is $\pi_{0.5}$ fine-tuned on 60 teleoperated demonstrations per task.
Its state consists of the six joint positions and the gripper opening, and an action consists of six joint commands and a gripper command.
The policy outputs chunks of $H = 10$ actions at 10\,Hz and executes a whole chunk before it replans, so $h = H$ in our real robot experiments.
An episode lasts at most 600 steps, i.e., 60\,s.

\textbf{Tasks.}
Both tasks require robot to disassemble components from a desktop motherboard that is placed in front of the robot.
In the first task the robot removes the CPU fan, with the instruction ``Extract the CPU fan and place it inside the yellow area as a low-value component.''
In the second task it removes a RAM module, with the instruction ``Extract the closest visible RAM stick and place it inside the blue area as a high-value component.''
Both tasks demand high precision. The policy must bring the gripper to a target pose at the component with an error of only a few millimeters, since a fixed skill then executes the removal from this pose. As instructed in~\cite{liu2026pacer}, a trial ends before this skill is executed, and it is successful if the skill can be executed reliably from the reached pose.

\textbf{Tree construction.}
The trees follow the procedure of the simulation, with the settings adapted to the robot. The trunk of each tree is a new teleoperated demonstration. Following the agentic setting~\cite{liu2026pacer}, the policy only performs the approach, and a rollout ends before the component is removed, so every branch state can be restored by simply lifting the arm and moving it back to the recorded joint configuration and gripper opening.
The outcome of every rollout is labeled automatically from the position of the tool center point, so tree construction needs no human judgment.
A rollout ends when the tool center point first descends to a trigger height, which is defined relative to the final position of the demonstration, and it counts as a success if the horizontal offset from that position is within a tolerance.
For the CPU fan, the trigger is the final height of the demonstration and the tolerance is 0.6\,cm in both horizontal directions.
For the RAM module, the trigger lies 2\,cm above the final height, and the tolerance is 0.5\,cm across the slot and 3\,cm along it.
A rollout that never reaches the trigger height counts as a failure.
Each candidate is probed with 6 rollouts and rechecked with 10.

\textbf{Data, training, and evaluation.}
We collect only 4 trees for the CPU fan and 3 trees for the RAM module, which yield 268 and 988 preference pairs. In most of these pairs the winner is a corrective branch. The loss covers all 10 actions of a chunk, because all of them are executed. We train the LoRA adapters for 10 epochs with $\beta = 100$, a peak learning rate of $6 \times 10^{-6}$, a batch size of 16, and 4 samples of $(\tau, \boldsymbol{\epsilon})$ per loss term. Each policy is run for 50 trials per task with different motherboard location.

\section{Additional Results}
\label{sec:additional}

\begin{figure*}[htbp]
\centering
\includegraphics[width=0.9\textwidth]{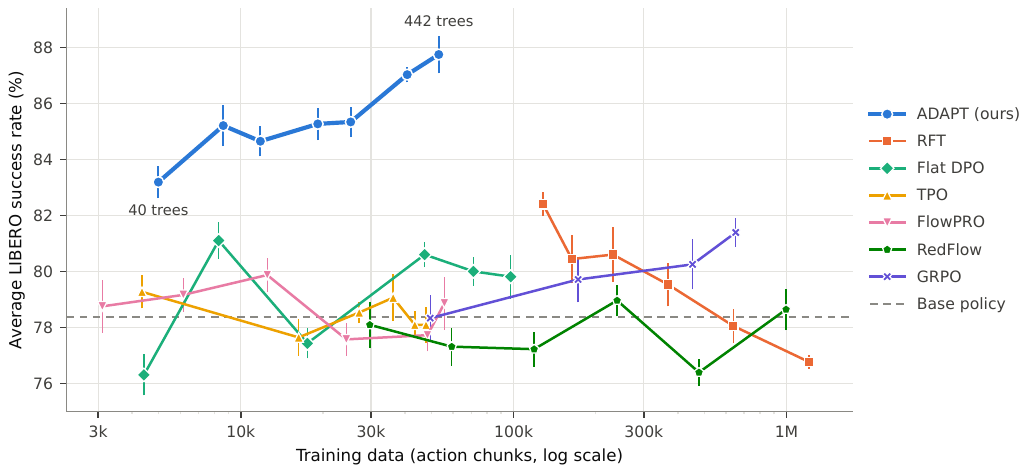}
\caption{Success rate on LIBERO against the amount of training data for $\pi_0$. Every baseline keeps the recipe of the main table, and only the amount of collected data changes. Error bars show the standard deviation over 10 seeds.}
\label{fig:scaling}
\end{figure*}

\textbf{Do the baselines lack data?}
A possible concern is that the baselines in Table~\ref{tab:libero} underperform simply because they are trained with insufficient data. To examine this possibility, we evaluate each $\pi_0$ baseline using varying amounts of training data, as shown in Figure~\ref{fig:scaling}. We keep the training recipe for each baseline identical to that in Table~\ref{tab:libero} and vary only the amount of collected data. Specifically, RFT uses between 1,268 and 41,600 rollouts across its two rounds, RedFlow between 768 and 25,600 rollouts, and GRPO between 1,000 and 6,400 rollouts in each of its four iterations. Flat DPO constructs between 2,208 and 48,780 preference pairs, TPO uses between 54 and 416 pairs of rollouts, and FlowPRO constructs between 2,391 and 42,955 preference pairs. We quantify the training data in terms of the action chunks used in the training loss, counting each preference pair as two chunks. For ADAPT, we vary the number of trees following Table~\ref{tab:trees} and apply both training stages.

Increasing the amount of data does not close the performance gap. Flat DPO, TPO, FlowPRO, and RedFlow show no consistent improvement, with success rates remaining between 76\% and 81.1\% across more than an order of magnitude in data volume. RFT actually degrades as more data is used, dropping from 82.4\% with the smallest dataset to 76.8\% with the largest. GRPO is the only baseline that improves steadily, from 78.3\% to 81.4\%. However, even with 12 times as much training data as ADAPT, it remains 6.4 points below ADAPT. Scaling it further is also expensive in training, since GRPO is an on-policy method. Each of its four iterations must collect fresh rollouts with the current policy and update the policy on all of them. In contrast, ADAPT with only 40 trees, corresponding to 5.0k action chunks, achieves 83.2\% for just one iteration, outperforming every baseline at every evaluated data scale, and its performance improves further as more trees are added. These results suggest that ADAPT's advantage cannot be explained by training data quantity alone, but stems from how its training data is constructed.

\begin{figure*}[htbp]
\centering
\includegraphics[width=\textwidth]{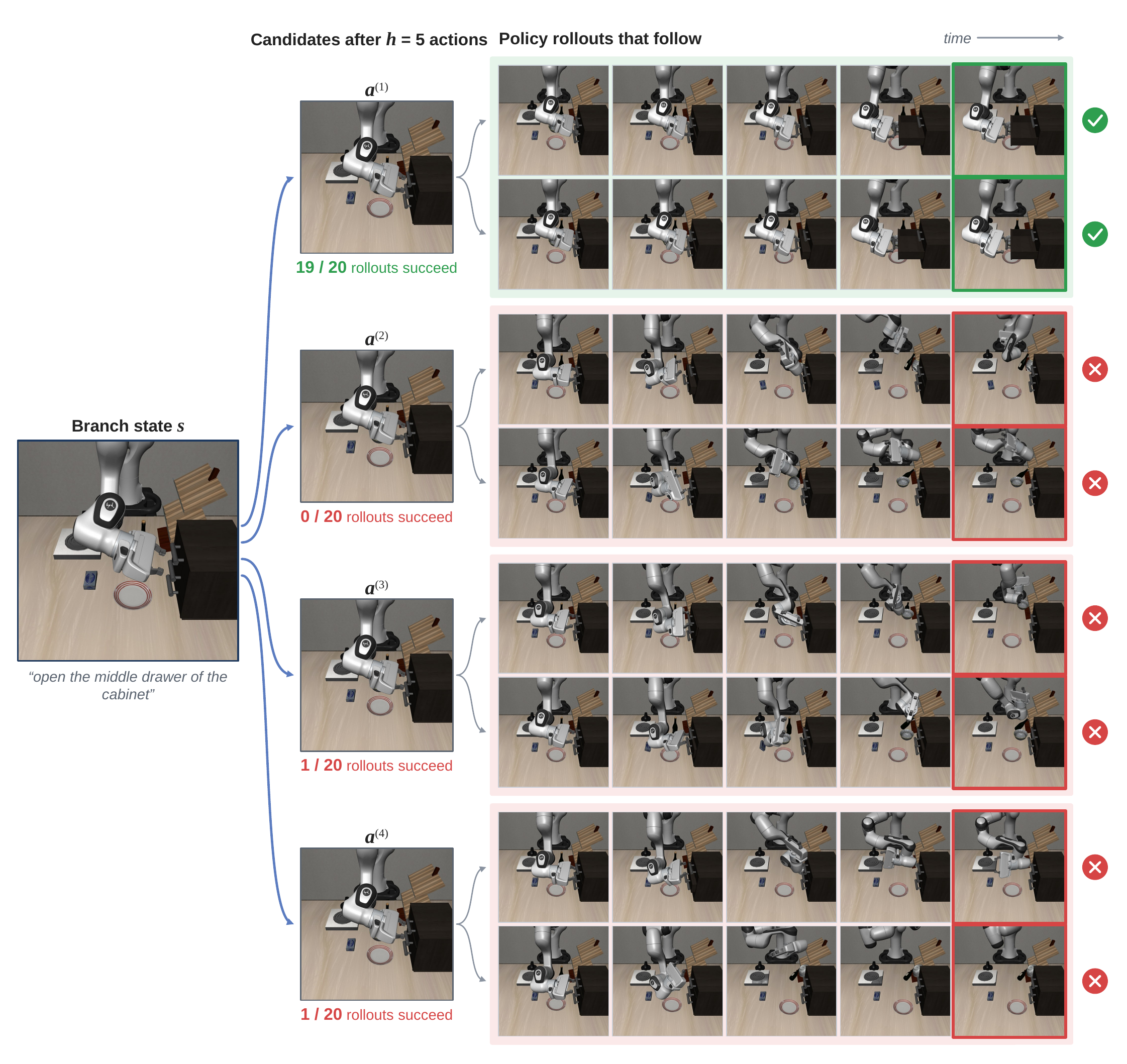}
\caption{Candidates that look alike can decide the outcome of the task. The figure shows a trunk node $s$ of a $\pi_0$ tree for the task \emph{open the middle drawer of the cabinet} and its $K = 4$ sibling branches, which are chunks sampled by the policy at $s$. After the first $h = 5$ actions of each branch, the four scenes are almost identical, and the end-effector positions differ by less than 7\,mm. The policy then takes over, and we show two rollouts for each branch. The number below each branch is its success count over the $m_2 = 20$ new rollouts that are used for labeling. The first branch $\mathbf{a}^{(1)}$ opens the drawer in 19 of these rollouts, whereas each of the other three succeeds at most once, and the robot moves the bowl or tips over the bottle instead.}
\label{fig:branch}
\vspace{-0.2in}
\end{figure*}

\begin{figure*}[htbp]
\centering
\includegraphics[width=\textwidth]{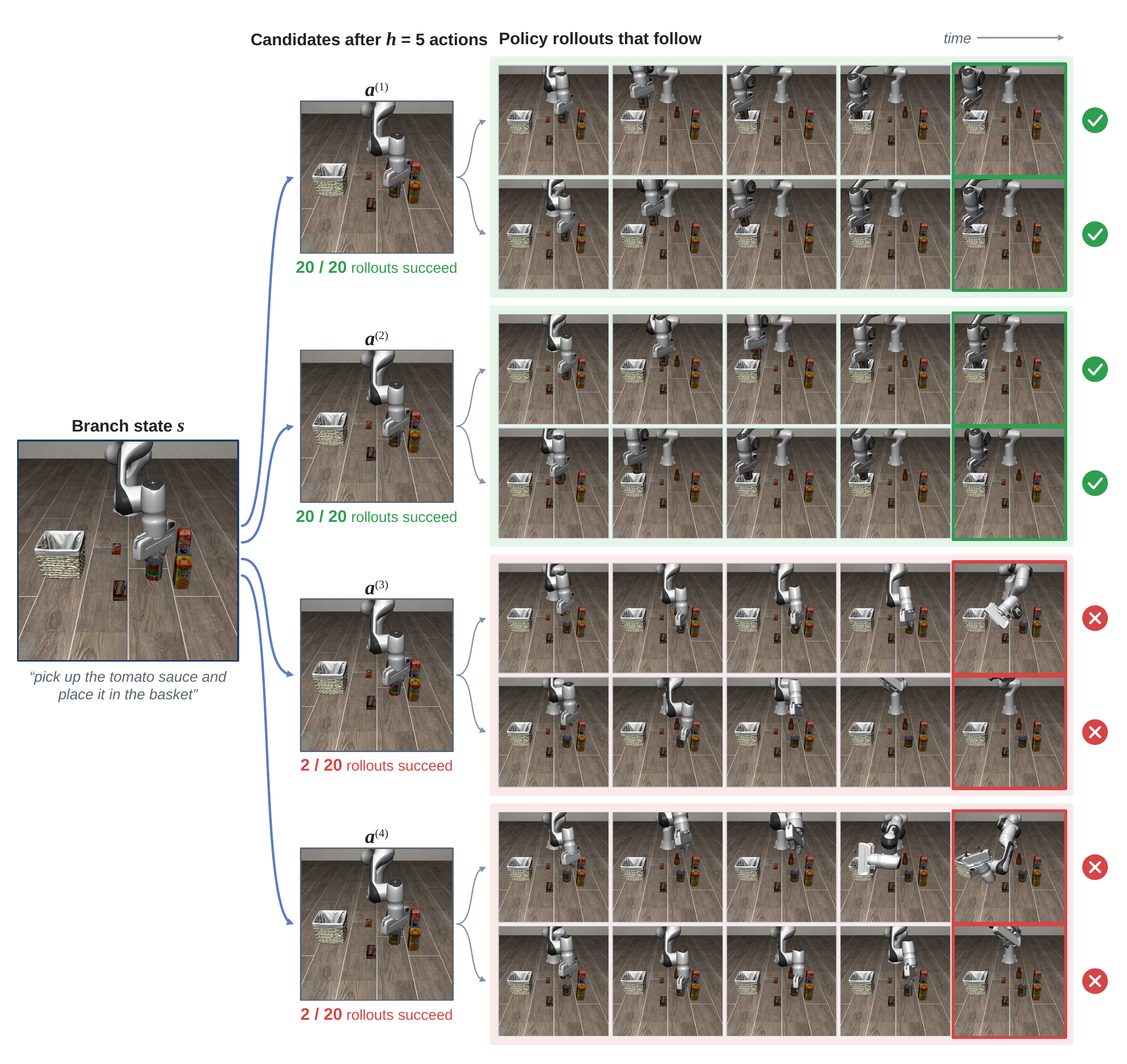}
\caption{Sibling branches that look alike lead to opposite outcomes. The figure shows a trunk node $s$ of a $\pi_0$ tree for the task \emph{pick up the tomato sauce and place it in the basket} and its $K = 4$ sibling branches, which are chunks sampled by the policy at $s$. After the first $h = 5$ actions of each branch, the four scenes are almost identical, and the end-effector positions differ by less than 1.2\,cm. The policy then takes over, and we show two rollouts for each branch. The number below each branch is its success count over the $m_2 = 20$ new rollouts that are used for labeling. The branches $\mathbf{a}^{(1)}$ and $\mathbf{a}^{(2)}$ place the can in the basket in all 20 rollouts, whereas $\mathbf{a}^{(3)}$ and $\mathbf{a}^{(4)}$ succeed in only 2 of 20. In their failed rollouts, the robot does not lift the can, which stays on the table.}
\label{fig:branch_tomato}
\end{figure*}

\textbf{Similar actions can lead to opposite outcomes.}
Figures~\ref{fig:branch} and~\ref{fig:branch_tomato} show two branch states from the trees of $\pi_0$.
In both, the four candidates are sibling branches, i.e., chunks that the policy itself samples at the same state.
After their first $h = 5$ actions the scenes can hardly be told apart, and the end-effector positions differ by less than 7\,mm in the first example and by less than 1.2\,cm in the second.
Yet the outcomes under policy takeover are far apart.
In the first example one branch succeeds in 19 of 20 rollouts and each of the other three in at most 1.
In the second example two branches succeed in all rollouts and the other two in only 2.

Three observations follow.
First, a single chunk at such a state largely decides whether the task succeeds.
A label for the whole trajectory cannot point to this chunk, whereas a preference between two candidates from the same state isolates it.
Second, the difference between a good and a bad candidate is not visible right after its execution.
It shows only when the policy continues from the resulting state, which is why ADAPT labels a candidate by repeated policy takeover and not by its immediate result.
Third, the policy already produces the successful chunk among its own samples.
It does not lack the skill at these states, but it also samples chunks that lead to failure. Our method can move probability from the failing samples to the successful ones

\begin{figure*}[htbp]
\centering
\includegraphics[width=\textwidth]{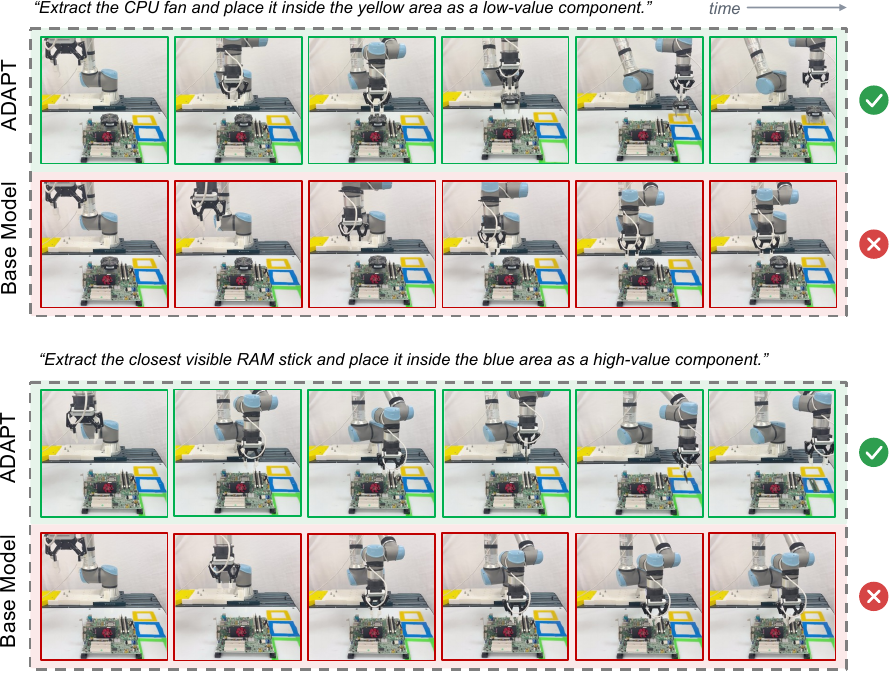}
\caption{Real-robot rollouts of ADAPT and the base policy on CPU fan removal (top) and RAM module removal (bottom). For each task, the two policies face the same scene, and the frames are shown in temporal order. ADAPT brings the gripper precisely to the component, which is then extracted and placed inside the target area. The base policy approaches the same component, but its gripper comes down next to it. The component cannot be grasped and stays on the motherboard.}
\label{fig:appendix_real}
\end{figure*}

\textbf{Rollouts on the real robot.}
Figure~\ref{fig:appendix_real} shows one rollout of ADAPT and one of the base policy for each real-robot task.
The base policy moves to the correct component in both tasks, so it has learned the overall motion from the demonstrations.
It fails in the last part of the approach, where the gripper comes down next to the component.
Both tasks tolerate an error of only a few millimeters, so even a small offset makes the extraction impossible. With ADAPT, the gripper reaches the component precisely in both tasks, and the component is then extracted and placed inside the target area.

\section{Limitations}
\label{sec:limitations}

ADAPT obtains reliable action-level labels by executing every candidate several times, which takes more interaction than learning from plain rollouts.
In simulation this cost is easy to bear, since the trees are independent of each other and are built in parallel, and Table~\ref{tab:trees} shows that a fraction of the trees already gives most of the gain.
On a real robot, however, building a tree takes considerable robot time.
Our real-robot experiments show that this effort pays off quickly, since three to four trees per task already raise the success rate by more than 35 points.
Still, collecting trees on hardware does not scale as easily as in simulation.
A promising way to remove this limit is a real-to-sim pipeline that moves the rollouts of the trees into simulation.
Our disassembly tasks suit this approach well.
Their difficulty lies in whether the policy can drive the end effector to the desired pose within a tolerance of a few millimeters, whereas the dexterous and contact-rich removal is carried out by a fixed skill.
The simulation therefore only has to reproduce the appearance of the scene and the motion of the arm, and not the contact dynamics.
A basic reconstruction of the workspace with Gaussian splatting could provide such an environment, in which trees can be collected in parallel at a large scale.
We leave this pipeline to future work.